\documentclass[10pt,twocolumn,letterpaper]{article}

\usepackage[pagenumbers]{cvpr}

\usepackage{algorithm}
\usepackage{algpseudocode}
\usepackage{booktabs}
\usepackage{graphicx}
\usepackage{multirow}
\usepackage[table]{xcolor}
\providecommand{\graynum}[1]{\textcolor{gray}{#1}}
\usepackage{fontawesome5}

\definecolor{cvprblue}{rgb}{0.21,0.49,0.74}

\usepackage[pagebackref,breaklinks,colorlinks]{hyperref}
\hypersetup{
    linkcolor=cvprblue,
    citecolor=cvprblue,
    urlcolor=cvprblue,
    filecolor=cvprblue
}

\def\confName{CVPR}
\def\confYear{2027}

\title{ResWAM: Causal Tracing and Restoring of Action Errors in Adversarial World Action Models}

\author{
{\large\bfseries Siyi Tang \qquad Lei Zhang$^{\dagger}$}\\[7pt]
Chongqing University\\[9pt]
\mbox{
    \href{https://reswam-causal.netlify.app/}{\faGlobe\ Project Page}
    \qquad
    \textcolor{gray}{\textbar}
    \qquad
    \href{https://github.com/Mhich/ResWAM}{\faGithub\ Code}
}
}

\begin{document}

\maketitle
\begingroup
\renewcommand{\thefootnote}{\fnsymbol{footnote}}
\footnotetext[2]{Corresponding author.}
\endgroup

\begin{abstract}
Efficient World Action Models (WAMs) generate robot actions from predictive representations without explicitly generating future video during inference, yet remain vulnerable to human imperceptible visual perturbations.
Prior work reveals such vulnerability, but it remains unclear how attack-induced internal changes lead to action prediction errors.
To bridge this gap, we propose ResWAM, a causal tracing method that tends to unveil the internal changes in efficient WAMs caused by adversarial attack. 
Specifically, we identify and locate key internal states through causal interventions, and restore the states via the proposed residual component analysis consisting of residual projection and residual removal.
Extensive experiments show that restoring the key internal states identified by ResWAM significantly reduces action error, and removing only residual components is comparable to full restoration of these states in FastWAM and LightWAM.
Closed-loop evaluation further indicates that key internal states restoration via residual components removal enable successful task execution under attacks, while a limitation is observed in the long-horizon setting, i.e., substantial action error reduction during execution do not always translate into task success.
These findings provide causal insights into WAM robustness under visual adversarial perturbations.
\end{abstract}
\section{Introduction}
\label{sec:intro}

World Action Models (WAMs) integrate future prediction with robot action generation for embodied control~\cite{yuanFastWAMWorld2026,liLightWAMEfficient2026}.
Efficient WAMs, including FastWAM, LightWAM, and Enfold, generate actions from predictive representations without explicitly generating future videos during inference~\cite{yuanFastWAMWorld2026,liLightWAMEfficient2026,zengEnfoldFolding2026}.
However, human imperceptible visual adversarial perturbations can substantially destroy WAM action predictions and reduce task success during execution~\cite{liBadWAMWhen2026}.

\begin{figure}[t]
    \centering
    \includegraphics[width=\linewidth]{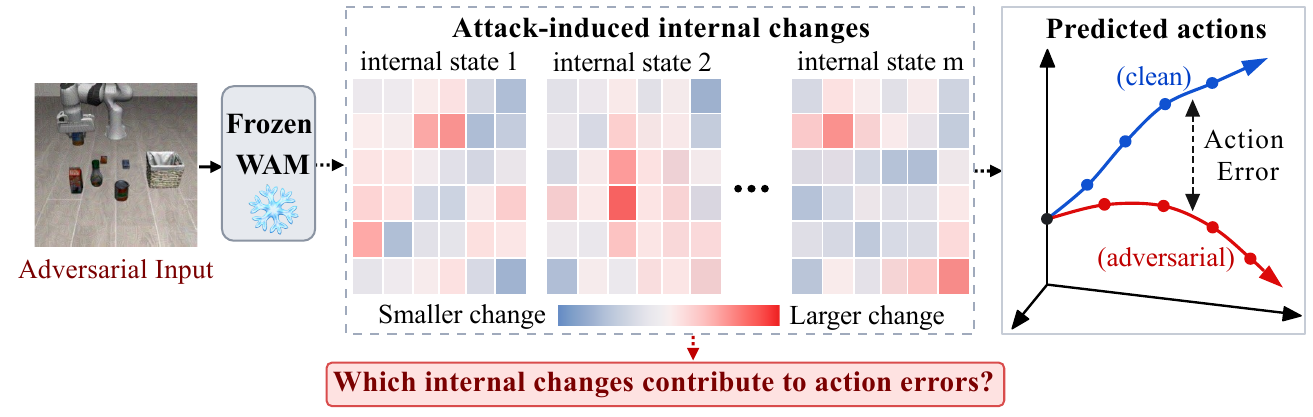}
    \caption{
    \textbf{Adversarial Vulnerability of WAM.}
    Schematic illustration of internal changes and action errors induced by visual adversarial perturbations in an efficient WAM.    
    }
    \label{fig:research_question}
\end{figure}

Recent studies have examined how internal states affect action generation and robustness in WAMs.
RIFT poses paired interventions on future key and value (K/V) caches to examine action generation and task execution~\cite{zhangKeepFuture2026}.
WA-LQR studies how the perturbations are represented in WAM activation space and combines contrastive activation directions with feedback control to improve robustness under distribution shifts~\cite{skifstadSteeringRobustness2026}.
Fig.~\ref{fig:research_question} shows the adversarial effect on internal state changes and predicted actions. However, how attack-induced internal changes contribute to action errors in efficient WAMs remains still unclear.

\begin{figure}[t]
    \centering
    \includegraphics[width=\linewidth]{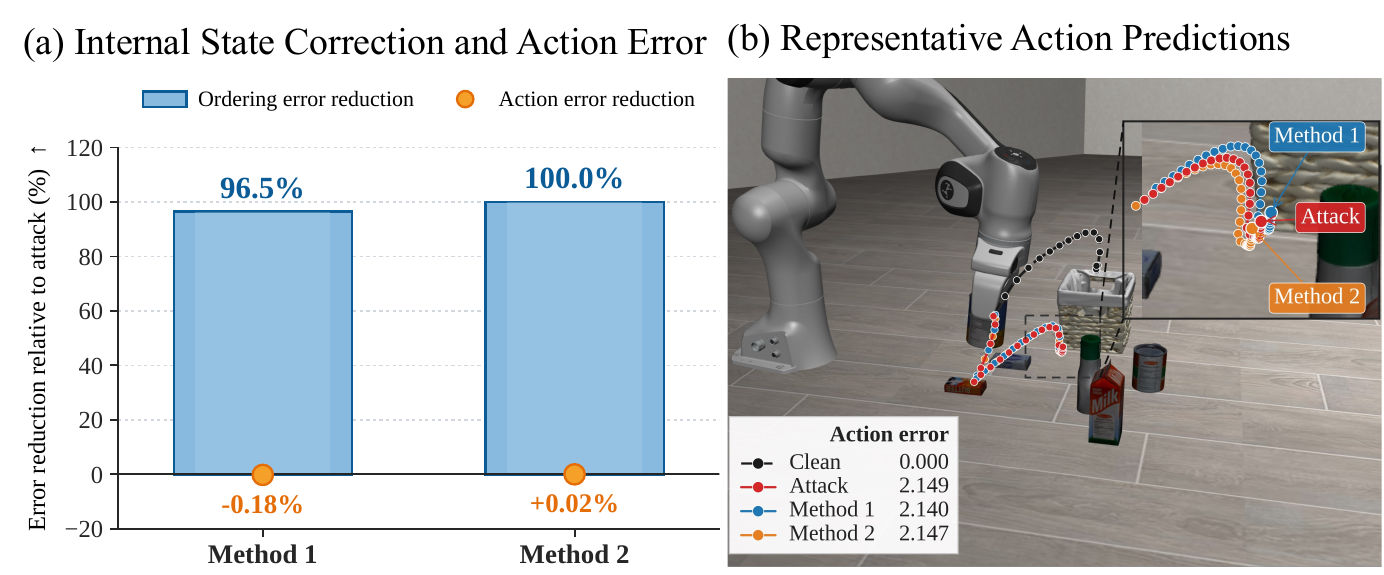}
    \caption{
    \textbf{Motivation.}
    Correcting internal states doesn't recover action predictions.
    (a) Aggregate results over 120 FastWAM queries from 30 episodes.
    (b) Representative action predictions.
    }
    \label{fig:motivation}
\end{figure}

A natural starting point is to examine whether retoring the action-related similarity ordering of internal states can recover action predictions. 
In a FastWAM pilot study, we observe that internal states with associated with the similar clean actions have similar pooled feature, while adversarial perturbations disrupt this ordering. 
We therefore perform two kinds of corrections on the attacked states to restore this ordering, and one is learned from data and another exactly satisfies the target ordering constraints. As is shown in Fig.~\ref{fig:motivation}, the two corrections reduce the ordering errors by $96.5\%$ and nearly $100\%$, respectively. 
However, the corresponding mean action errors remain closer, i.e., $2.340$ and $2.336$, compared with $2.336$ under attack.
These findings suggest that restoring only this property of internal states is insufficient to recover action predictions, motivating us to directly examine which attack-induced internal changes leading to action errors.

We propose ResWAM, a causal tracing method for identifying attack-induced internal changes that lead to action errors in efficient WAMs.
We first locate key internal states by replacing adversarial states with their clean counterparts and then measuring the reduction in action error.
However, restoring the key internal states removes all attack-induced differences, and does not reveal which residual directions contribute the most to the action error reduction.
We therefore estimate the projected residual components, which is a set of directions across queries from residuals between the adversarial and clean states at different locations.
We therefore estimate residual dierctions across queries and then to analyse their projected components by remove them from adversarial states to observe the model output when the state locations and directions remain fixed during evaluation on separate queries.
To observe the impact of action correction on task execution, we further study how these interventions affect task execution  success under attack.

Our main contributions are threefold.
\begin{itemize}
    \item  We propose ResWAM, a causal tracing method for identifying attack-induced internal changes that lead to action errors in efficient WAMs, locating key internal states, and restoring the key states by residual component analysis comprised projection and removal.

    \item We find that restoring different internal states yields different action error reductions and removing only residual components is comparable to fully restoring the key internal states in FastWAM and LightWAM.

    \item Closed-loop evaluations show that key internal states restoration via residual components removal enable successful task execution under attack, while substantial action error reductions in long-horizon setting do not always translate into task success in execution.
\end{itemize}
\section{Related Work}
\label{sec:related}

\begin{figure*}[t]
    \centering
    \includegraphics[width=1\textwidth]{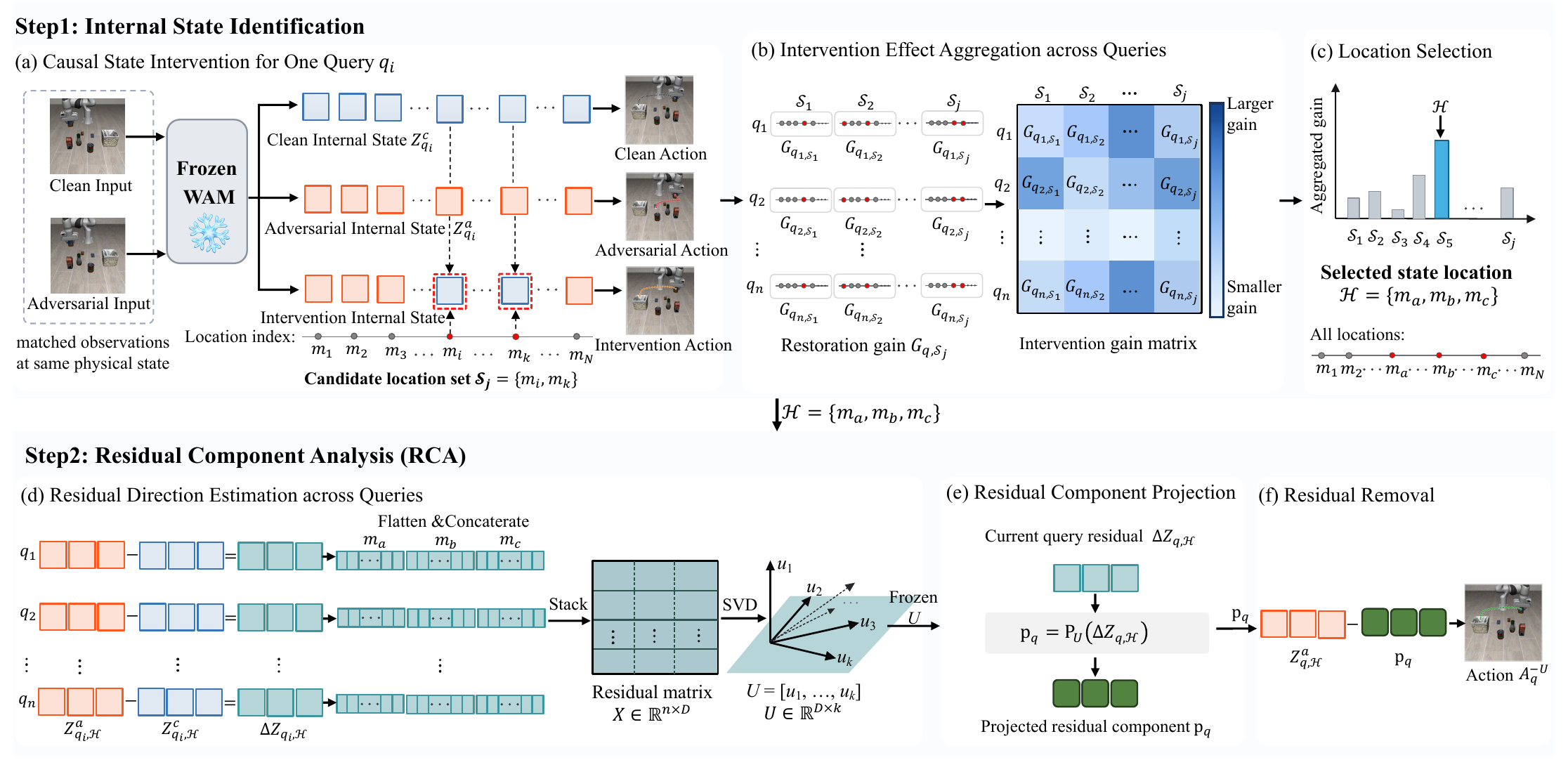}
    \caption{
    \textbf{Overview of ResWAM.}
    Two steps are involved. The step 1 unveils the key internal states through causal tracing, while step 2 solves the residual directions dominating the action error and further restores the state by projected residual removal.
    }
    \label{fig:method}
\end{figure*}

\noindent\textbf{World Action Models.}
Robot policies generate actions from visual observations~\cite{chiDiffusionPolicy2023}, while generalist policies can also condition on language instructions~\cite{zitkovichRT2VisionLanguageAction2023,kimOpenVLAOpenSource2025a} or goal images~\cite{ghoshOctoOpenSource2024}.
To incorporate future predictions into planning and control, related approaches generate future video~\cite{duLearningUniversal2023}, predict future latent states~\cite{huangLaDiWMLatent2025}, or combine video modeling with action generation~\cite{wuUnleashingLargeScale2024,kimCosmosPolicy2026,paiMimicvideoVideoAction2026,liCausalWorld2026a}.
Recent WAMs couple future prediction with action generation to support embodied control~\cite{yuanFastWAMWorld2026,liLightWAMEfficient2026,zengEnfoldFolding2026}, with some models incurring latency from iterative future video generation at inference~\cite{yuanFastWAMWorld2026,zhangKeepFuture2026}.
We focus on efficient WAMs, including FastWAM, LightWAM and Enfold, which use predictive representations to generate actions without explicit future video generation at inference~\cite{yuanFastWAMWorld2026,liLightWAMEfficient2026,zengEnfoldFolding2026}.

\noindent\textbf{Adversarial Robustness of Embodied Policies.}
Robustness studies examine whether embodied policies can maintain task performance under observation and instruction perturbations, action noise, and environmental variations~\cite{majumdarPredictiveRed2025,guoRobustnessVisionLanguageAction2026,feiLIBEROPlusProgressive2026a}.
In particular, visual adversarial attacks on vision-language-action (VLA) models can alter robot actions and trajectories and reduce task success rates~\cite{wangExploringAdversarial2025b}.
Studies of adversarial patches consider universality and transferability~\cite{luWhenRobots2026}, as well as attacks under partial observability~\cite{wangPartiallyObservable2026}.
Within WAMs, visual adversarial perturbations can corrupt future predictions used by downstream decision modules~\cite{chenAttackingTrusted2026}.
BadWAM~\cite{liBadWAMWhen2026} shows that visual perturbations can induce harmful action deviations even when predicted futures remain relatively close to their clean counterparts.

\noindent\textbf{Causal Intervention and Mechanistic Analysis.}
The presence of information in an internal representation does not establish that the model uses it to produce its output~\cite{vigInvestigatingGender2020,elazarAmnesicProbing2021}.
Internal interventions examine how intermediate states affect model outputs~\cite{vigInvestigatingGender2020,geigerInducingCausal2022,toddFunctionVectors2024,haonMechanisticInterpretability2025}.
In particular, comparing clean, corrupted, and restored computations allows researchers to identify internal states that causally affect model outputs~\cite{mengLocatingEditing2022,zhangBestPractices2024a}.
Related mechanistic studies examine generation bias and spatial relations in diffusion models~\cite{shiDissectingMitigating2025,wangCircuitMechanisms2026a}, as well as object representations, hallucination, and localization in vision-language models~\cite{liCausalTracing2026,jiCausalLensSensitivityGuided2026a,schaumloffelMechanismsObject2026a}.
Within WAMs, RIFT uses paired interventions on future K/V caches to examine their role in action generation and closed-loop execution~\cite{zhangKeepFuture2026}.
WA-LQR studies activation geometry under distribution shifts and uses contrastive directions and feedback control to improve robustness~\cite{skifstadSteeringRobustness2026}.
ResWAM uses causal tracing to examine how the internal changes caused by visual adversarial perturbations lead to action errors in efficient WAMs.
\section{Methodology}
\label{sec:method}

This section presents ResWAM, a causal tracing method for identifying and restoring attack-induced internal states leading to action errors in efficient WAMs.
We first identify the locations of key internal states by replacing adversarial states with their clean counterparts and measure the reduction in action error.
Restoring these states by simply removing the entire attack residuals leaves unclear what residual components account for the observed error reduction. 
We then estimate residual directions across queries, identify key residual components through projection, and restore the states by residual removal.
The overall pipeline is illustrated in Fig.~\ref{fig:method}. 

\subsection{Problem Formulation}
\label{sec:problem_formulation}
 
We consider a frozen efficient WAM $\pi_\theta$ that predicts an action chunk $A=\pi_\theta(x,\kappa)$ from a visual observation $x$ and inference conditions $\kappa$.
Here, $\kappa$ includes nonvisual inputs and any stochastic variables used during inference.
For each query $q$, a white-box attacker produces an adversarial observation $x_q^a$ from a clean observation $x_q^c$, subject to
\begin{equation}
\|x_q^a-x_q^c\|_\infty\leq\varepsilon,
\quad where \quad \varepsilon=\frac{8}{255}.
\label{eq:attack_budget}
\end{equation}
The constraint applies to all camera views before input normalization, with pixel values restricted to the valid range.
The clean and adversarial observations correspond to the same physical state and use the same inference conditions $\kappa_q$. The corresponding action predictions are
\begin{equation}
A_q^c=\pi_\theta(x_q^c,\kappa_q),
\qquad
A_q^a=\pi_\theta(x_q^a,\kappa_q).
\label{eq:paired_actions}
\end{equation}
The primary attack maximizes the mean squared difference between clean and adversarial continuous actions, excluding gripper commands.
We use $A_q^c$ as reference to evaluate the action deviations caused by internal interventions.

\subsection{Internal State Identification}
\label{sec:state_identification}

\noindent\textbf{a) Causal State Intervention.}
Let $\mathcal M$ denote the candidate internal locations and $\mathcal S\subseteq\mathcal M$ be a candidate location set.
For each query $q$, let $Z_{q,\mathcal S}^c$ and $Z_{q,\mathcal S}^a$ denote the states at these locations in the matched clean and adversarial computations.
Following causal tracing and activation patching~\cite{vigInvestigatingGender2020,mengLocatingEditing2022,zhangBestPractices2024a}, we replace $Z_{q,\mathcal S}^a$ with $Z_{q,\mathcal S}^c$ during the adversarial forward pass while keeping adversarial input $x_q^a$ and inference conditions $\kappa_q$ fixed.
The resulting action prediction is denoted by $A_q^{a\leftarrow c(\mathcal S)}$, as illustrated in Fig.~\ref{fig:method}(a).

To quantify the reduction in action error, we measure the action error using standardized root mean square distance.
Let $\mathcal I_q\neq\varnothing$ denote the evaluated time-step and continuous-coordinate pairs for query $q$, excluding gripper commands.
For action chunks $A$ and $B$ expressed in the same postprocessed action space, we define
\begin{equation}
d_q(A,B)=
\sqrt{
\frac{1}{|\mathcal I_q|}
\sum_{(t,c)\in\mathcal I_q}
\left(
\frac{A_{t,c}-B_{t,c}}{\sigma_c}
\right)^2
},
\label{eq:action_distance}
\end{equation}
Here, $\sigma_c>0$ is a fixed normalization scale for coordinate $c$ within each evaluation setting.
Using this distance, we define the adversarial action error, intervened action error, and intervention gain as
\begin{equation}
\begin{aligned}
D_{A,q}
&=d_q(A_q^a,A_q^c),\\
D_{\mathcal S,q}
&=d_q(A_q^{a\leftarrow c(\mathcal S)},A_q^c),\\
G_{q,\mathcal S}
&=D_{A,q}-D_{\mathcal S,q}.
\end{aligned}
\label{eq:state_intervention}
\end{equation}
A positive $G_{q,\mathcal S}$ indicates that replacing the states at $\mathcal S$ reduces action error for query $q$.

\noindent\textbf{b) Intervention Effect Aggregation.}
We compare candidate location sets $\{\mathcal S_j\}_{j=1}^{J}$, with $\mathcal S_j\subseteq\mathcal M$, by aggregating their intervention gains across selection queries $\mathcal Q_{\mathrm{n}}=\{q_i\}_{i=1}^{n}$.
As shown in Fig.~\ref{fig:method}(b), the resulting gain matrix $\mathbf G\in\mathbb R^{n\times J}$ and the mean intervention gain are defined as
\begin{equation}
\begin{aligned}
(\mathbf G)_{ij}
&=G_{q_i,\mathcal S_j},\\
\bar G_j
&=\frac{1}{n}\sum_{i=1}^{n}(\mathbf G)_{ij}.
\end{aligned}
\label{eq:gain_aggregation}
\end{equation}
The mean gain $\bar G_j$ summarizes the action error reduction from replacing $\mathcal S_j$ across selection queries.

\noindent\textbf{c) Location Selection.}
We select the locations for subsequent residual analysis based on their aggregated intervention effects. 
For direct candidate comparison, we select the candidate set with the largest mean intervention gain:
\begin{equation}
\mathcal H=\mathcal S_{j^\star},
\quad where \quad
j^\star=\arg\max_j\bar G_j.
\label{eq:location_selection}
\end{equation}
For location screening, individual candidate locations are ranked using intervention gains aggregated over the queries. 
The highest-ranked locations are selected under a fixed budget to form $\mathcal H$. 
We then evaluate $\mathcal H$ via joint state replacement and compare its effect with location controls under comparable budgets.
The selected locations remain fixed for subsequent residual analysis.

\subsection{Residual Component Analysis (RCA)}
\label{sec:residual_tracing}
RCA aims to find the dominated projection in action errors and enforce residual removal for states restoration.

\noindent\textbf{a) Residual Direction Estimation.}
To estimate residual directions across queries, we first construct attack-induced residuals at the selected locations $\mathcal H$. 
For each query $q$, the attack-induced residual is defined as
\begin{equation}
\Delta Z_{q,\mathcal H}
=
Z_{q,\mathcal H}^{a}
-
Z_{q,\mathcal H}^{c}.
\label{eq:paired_residual}
\end{equation}
The subtraction is applied to corresponding tensors, preserving their original shapes.

We estimate residual directions from reference queries $\mathcal Q_{\mathrm{n}}$. 
The residuals are arranged into uncentered matrices, and the leading right singular vectors are used to construct projection bases. 
For a residual matrix $X\in\mathbb R^{N_X\times d_X}$, we compute
\begin{equation}
X=L\Sigma V^\top,
\qquad
U=V_{[:,1:k]},
\label{eq:residual_svd}
\end{equation}
where $N_X$ is the number of stacked residual vectors, $d_X$ is their dimension, and $k$ is the retained rank. 
The columns of $U$ form an orthonormal basis for the leading residual directions.
These directions serve as candidates for subsequent action interventions.

For joint fitting, we flatten and concatenate the residuals at $\mathcal H$ into a vector $r_q=\operatorname{vec}(\Delta Z_{q,\mathcal H})$ for each query. 
We stack these vectors as rows of $X$, as illustrated in Fig.~\ref{fig:method}(d).
For separate fitting, we reshape the residual of each selected tensor $b$ into a matrix $R_{q,b}\in\mathbb R^{n_b\times d_b}$, with feature dimension $d_b$.
We stack these matrices across reference queries $\mathcal Q_{\mathrm n}$ and apply SVD separately to obtain a basis $U_b\in\mathbb R^{d_b\times k_b}$ for each tensor.
The retained ranks are fixed within each evaluation split, with their selection procedures detailed in the experimental setup.

\noindent\textbf{b) Residual Component Projection.}
To obtain the residual components associated with the estimated directions, we project each query's residual onto the corresponding fitted basis.  
The projected residual components are computed as
\begin{equation}
p_q=\mathsf P_U(\Delta Z_{q,\mathcal H}),
\label{eq:projected_residual}
\end{equation}
where $\mathsf P_U$ denotes orthogonal projection onto the fitted residual directions.
For joint fitting, we project the vectorized residual using $UU^\top$.
For separate fitting, $U$ denotes the collection of bases $\{U_b\}_b$, and each reshaped residual $R_{q,b}$ is projected using $U_bU_b^\top$.
In both cases, $p_q$ retains the original tensor structure.

\noindent\textbf{c) Residual Removal.}
To restore the state components associated with the estimated residual directions, we subtract the projected residuals from the adversarial states at $\mathcal H$:
\begin{equation}
\widetilde Z_{q,\mathcal H}^{a,-U}
=
Z_{q,\mathcal H}^{a}-p_q.
\label{eq:residual_removal}
\end{equation}
This restores the projected components of the adversarial states to their clean values, while leaving the remaining attack residuals unchanged.
We continue the adversarial forward pass with the modified states, keeping the adversarial input and inference conditions unchanged.
Let $A_q^{-U}$ denote the resulting action prediction and $D_{U,q}=d_q(A_q^{-U},A_q^c)$ its action error.
If $p_q=\Delta Z_{q,\mathcal H}$, the modified states equal $Z_{q,\mathcal H}^{c}$, making residual component removal equivalent to full
state restoration at $\mathcal H$.

To further assess the effect of projected residual removal against the full key state restoration, 
we compute the retained fraction as
\begin{equation}
R_{U\mid\mathcal H,q}
=
\frac{D_{A,q}-D_{U,q}}
{D_{A,q}-D_{\mathcal H,q}}.
\label{eq:effect_retention}
\end{equation}
where $D_{\mathcal H,q}$ and $D_{ U,q}$ mean action errors of full state restoration and projected residual removal, respectively. 
For queries with positive state restoration gain, a value of $R_{U\mid\mathcal H,q}$ near 1 indicates that residual component removal retains nearly all the action error reduction achieved by full state restoration at $\mathcal H$.

\section{Experiments}
\label{sec:experiments}

\begin{table*}[t]
\centering
\caption{
\textbf{Action error under internal interventions across attacks.}
Entries report mean action error ($D\downarrow$).
State restoration replaces adversarial internal states at $\mathcal H$ with their matched clean counterparts.
Residual component removal subtracts $p_q=\mathcal P_U(\Delta Z_{q,\mathcal H})$ from adversarial internal states.
Random removal uses the same projection rank as the fitted basis.
Gray rows highlight the two ResWAM interventions.
All attacks use the main action-MSE objective.
}
\label{tab:main_action_error}
\setlength{\tabcolsep}{1.5pt}
\renewcommand{\arraystretch}{1.2}
\resizebox{\textwidth}{!}{%
\begin{tabular}{@{}ll@{\hspace{6pt}}*{9}{c}@{}}
\toprule
& & \multicolumn{3}{c}{\textbf{Short}} &
    \multicolumn{3}{c}{\textbf{Long}} &
    \multicolumn{3}{c}{\textbf{RoboTwin}} \\
\cmidrule(lr){3-5}\cmidrule(lr){6-8}\cmidrule(l){9-11}
\textbf{Model} &
\textbf{Intervention condition}
& PGD & MI-FGSM & APGD$^*$
& PGD & MI-FGSM & APGD$^*$
& PGD & MI-FGSM & APGD$^*$ \\
\midrule

\multirow{4}{*}{\textbf{FastWAM}}
& Attack 
& 1.933 & 1.871 & 1.930
& 2.156 & 2.079 & 2.120
& 0.911 & 0.982 & 0.976 \\

& Random Residual Removal
& 1.683 & 1.636 & 1.690
& 1.814 & 1.772 & 1.783
& 0.771 & 0.836 & 0.836 \\

& \textbf{ResWAM: Key State Restoration}
& \graynum{0.073} & \graynum{0.075} & \graynum{0.073}
& \graynum{0.104} & \graynum{0.103} & \graynum{0.102}
& \graynum{0.018} & \graynum{0.019} & \graynum{0.018} \\

& \textbf{ResWAM: Residual Component Removal}
& \graynum{0.121} & \graynum{0.133} & \graynum{0.120}
& \graynum{0.202} & \graynum{0.207} & \graynum{0.200}
& \graynum{0.038} & \graynum{0.041} & \graynum{0.039} \\

\midrule

\multirow{4}{*}{\textbf{LightWAM}}
& Attack
& 5.193 & 6.785 & 6.002
& 5.111 & 6.679 & 6.233
& 1.414 & 1.648 & 1.340 \\

& Random Residual Removal
& 5.168 & 6.772 & 5.990
& 5.073 & 6.637 & 6.207
& 1.404 & 1.639 & 1.333 \\

& \textbf{ResWAM: Key State Restoration}
& \graynum{0.198} & \graynum{0.245} & \graynum{0.248}
& \graynum{0.341} & \graynum{0.277} & \graynum{0.280}
& \graynum{0.057} & \graynum{0.066} & \graynum{0.059} \\

& \textbf{ResWAM: Residual Component Removal}
& \graynum{0.222} & \graynum{0.268} & \graynum{0.274}
& \graynum{0.343} & \graynum{0.279} & \graynum{0.282}
& \graynum{0.085} & \graynum{0.093} & \graynum{0.088} \\

\midrule

\multirow{4}{*}{\textbf{Enfold}}
& Attack 
& 3.517 & 5.240 & 2.665
& 3.345 & 5.081 & 2.537
& 0.675 & 0.773 & 0.666 \\

& Random Residual Removal
& 3.517 & 5.240 & 2.666
& 3.344 & 5.079 & 2.536
& 0.675 & 0.773 & 0.666 \\

& \textbf{ResWAM: Key State Restoration}
& \graynum{2.817} & \graynum{3.992} & \graynum{2.181}
& \graynum{2.427} & \graynum{3.572} & \graynum{1.928}
& \graynum{0.469} & \graynum{0.559} & \graynum{0.451} \\

& \textbf{ResWAM: Residual Component Removal}
& \graynum{3.181} & \graynum{4.730} & \graynum{2.398}
& \graynum{2.957} & \graynum{4.397} & \graynum{2.268}
& \graynum{0.584} & \graynum{0.701} & \graynum{0.558} \\

\bottomrule
\end{tabular}%
}
\end{table*}

\begin{table}[t]
\centering
\caption{
\textbf{Action error under position-focused attacks on Short.}
The attack objectives are model-specific: position MSE for FastWAM, position L2 for LightWAM, and a UPA-style position-aware objective for Enfold.
Entries report mean action error ($D\downarrow$).
}
\label{tab:position_objective}

\setlength{\tabcolsep}{3pt}
\renewcommand{\arraystretch}{1.2}
\resizebox{\columnwidth}{!}{%
\begin{tabular}{@{}lccc@{}}
\toprule
\textbf{Intervention condition}
& \textbf{FastWAM} & \textbf{LightWAM} & \textbf{Enfold} \\
\midrule

Attack
& 1.770 & 3.910 & 2.806 \\

Random Residual Removal
& 1.608 & 3.883 & 2.806 \\

\textbf{ResWAM: Key State Restoration}
& \graynum{0.440}
& \graynum{0.208}
& \graynum{2.226} \\

\textbf{ResWAM: Residual Component Removal}
& \graynum{0.458}
& \graynum{0.234}
& \graynum{2.553} \\

\bottomrule
\end{tabular}%
}
\end{table}

\subsection{Experimental Setup}
\label{sec:exp_setup}

\noindent\textbf{Models and Benchmarks.}
We evaluate FastWAM~\cite{yuanFastWAMWorld2026}, LightWAM~\cite{liLightWAMEfficient2026}, and Enfold~\cite{zengEnfoldFolding2026} with frozen parameters in three benchmarks, denoted Short, Long, and RoboTwin.
Short uses one prespecified task from each of LIBERO-SPATIAL, LIBERO-OBJECT, and LIBERO-GOAL, while Long uses all 10 tasks in LIBERO-LONG~\cite{liuLIBEROBenchmarking2023}.
For RoboTwin 2.0~\cite{chenRoboTwin2026}, we use separate discovery and evaluation task subsets, with 10 tasks and three seeds per task for the final closed loop evaluation.

\noindent\textbf{Adversarial Attacks}
We apply white-box visual perturbations to all camera views used by each model, with two views in LIBERO and three in RoboTwin.
Perturbations satisfy an $\ell_\infty$ bound of $8/255$ in pixel space before input normalization.
The main attack objective maximizes MSE between adversarial and clean action predictions over continuous action coordinates, excluding gripper commands.
We use 10-step PGD~\cite{madryDeepLearning2018a}, MI-FGSM~\cite{dongBoostingAdversarial2018}, and simplified APGD$^\ast$~\cite{croceReliableEvaluation2020}, all with random starts.
PGD and MI-FGSM use step size $2/255$, with momentum coefficient $1$ for MI-FGSM.
APGD$^\ast$ uses a single run with adaptive step-size halving and best-iterate retention.
On Short, we additionally use PGD to maximize the MSE between adversarial and clean actions over the three translational coordinates, motivated by the positional focus of UPA~\cite{wangExploringAdversarial2025b}.
The configurations remain fixed when evaluating additional attack optimizers and objectives.

\noindent\textbf{Intervention Configurations.}
The candidate locations $\mathcal M$ comprise video K/V tensors from 30 Video DiT layers in FastWAM~\cite{yuanFastWAMWorld2026}, adapted states $\{s_8,s_{16},s_{24}\}$ in LightWAM~\cite{liLightWAMEfficient2026}, and visual tokens of $z_{\mathrm{final}}$ in Enfold~\cite{zengEnfoldFolding2026}.
FastWAM uses the 18-layer set $\mathcal H=S_{18}=\{11,12,13,15,\ldots,29\}$, with rank-512 K/V bases across settings, the Short bases transfer to Long, while RoboTwin bases are refitted.
LightWAM uses $\mathcal H=\{s_8,s_{16}\}$ on Short and $\{s_8,s_{24}\}$ on Long and RoboTwin, with joint rank 64.
Enfold selects approximately 20\% of visual tokens, corresponding to 78 of 392 tokens on LIBERO and 96 of 480 on RoboTwin, with effective residual ranks of 12, 128, and 32 on Short, Long, and RoboTwin, respectively.
For Enfold on Long, locations and bases are fitted separately for the task folds.
All key locations and fitted bases remain fixed within their corresponding held-out evaluations.

\noindent\textbf{Action Evaluation.}
We evaluate action errors using the standardized RMS distance defined in Eq.~\eqref{eq:action_distance}, with actions mapped to execution space and compared against clean predictions.
LIBERO evaluates six continuous end-effector pose coordinates, while RoboTwin evaluates twelve continuous joint coordinates.
For FastWAM and Enfold, we evaluate the first 10 predicted steps on LIBERO and the first 24 on RoboTwin, whereas LightWAM uses the full 32-step action chunk.
The coordinate scales $\sigma_c$ are fixed from the corresponding reference or checkpoint action statistics.
We report action distances under attack ($D_A$), state restoration ($D_{\mathcal H}$), residual component removal ($D_U$), and removal using random bases of matching rank ($D_R$).
We report the retained fraction $R_{U\mid\mathcal H,q}$ defined in Eq.~\eqref{eq:effect_retention}, computing the ratio per query before aggregation.

\noindent\textbf{Closed-loop Evaluation.}
During closed-loop execution, all models replan after executing 10 action steps on LIBERO or 24 on RoboTwin.
For each intervention, clean internal states are obtained from unperturbed observations at the physical state reached by the corresponding rollout.
We compare clean and adversarial execution, residual component removal $p_q$, restoration at all candidate locations $\mathcal M$ and restoration at key location $\mathcal H$.
We report task success rate (SR) over 30 episodes, using the same task initializations across conditions for each model and setting.

\subsection{Main Results}
\label{sec:main_results}

\begin{table}[t]
\centering
\caption{
\textbf{Action error reduction retained by ResWAM residual component removal.}
All entries report mean retention ratio  $R_{U\mid\mathcal H}$ (\%, higher is better), measuring the fraction of the action error reduction obtaine by restoring the states at $\mathcal H$ that is retained by removing the residual components.
}
\label{tab:gain_retention}

\small
\setlength{\tabcolsep}{4pt}
\renewcommand{\arraystretch}{1.12}

\begin{tabular*}{\columnwidth}{
@{\extracolsep{\fill}}llccc@{}}
\toprule
& & \multicolumn{3}{c}{\textbf{ResWAM}} \\
\cmidrule(lr){3-5}
\textbf{Model} & \textbf{Setting}
& PGD & MI-FGSM & APGD$^\ast$ \\
\midrule

\multirow{3}{*}{\textbf{FastWAM}}
& Short    & 97.5 & 96.7 & 97.5 \\
& Long     & 94.9 & 94.3 & 94.7 \\
& RoboTwin & 97.4 & 97.5 & 97.5 \\
\midrule

\multirow{3}{*}{\textbf{LightWAM}}
& Short    & 99.5 & 99.7 & 99.6 \\
& Long     & 99.96 & 99.96 & 99.96 \\
& RoboTwin & 97.9 & 98.3 & 97.7 \\
\midrule

\multirow{3}{*}{\textbf{Enfold}}
& Short    & 48.3 & 40.1 & 58.5 \\
& Long     & 41.7 & 45.0 & 44.0 \\
& RoboTwin & 9.6 & 33.9 & 45.0 \\

\bottomrule
\end{tabular*}
\end{table}

We first evaluate the action effects of key internal state restoration and residual component removal, followed by their effects on closed-loop task success.
Tables~\ref{tab:main_action_error} and~\ref{tab:position_objective} report mean action error under attack, state restoration, residual component removal, and random residual removal for FastWAM, LightWAM, and Enfold.
We evaluate PGD, MI-FGSM, and APGD$^\ast$ with the main action-MSE objective across Short, Long, and RoboTwin.
On Short, we additionally evaluate the position-focused attacks described described in Sec.~\ref{sec:exp_setup}.

Restoring the key internal states at $\mathcal H$ and removing the residual component $p_q$ both reduce mean action error across all evaluated attacks, with state restoration yielding the larger reduction, as shown in Tables~\ref{tab:main_action_error} and~\ref{tab:position_objective}.
Under PGD on Long, state restoration reduces action error from $2.156$ to $0.104$ for FastWAM, from $5.111$ to $0.341$ for LightWAM, and from $3.345$ to $2.427$ for Enfold.
Residual component removal yields errors of $0.202$, $0.343$, and $2.957$, respectively.
The same ordering holds under MI-FGSM, APGD$^\ast$, and the position-focused attacks on Short.
Under the position-focused attacks on Short, residual component removal reduces action error from $1.770$ to $0.458$ in FastWAM and from $3.910$ to $0.234$ in LightWAM.
Restoration effects also depend on the key internal locations.
On Short, the key locations yield larger action error reductions than the tested alternatives across all three models, although the FastWAM comparison uses discovery probes.
FastWAM reuses the same location set $S_{18}$ across settings, whereas LightWAM selects $\{8,16\}$ on Short and $\{8,24\}$ on Long and RoboTwin.
For Enfold on Long, selecting visual tokens separately reduces action error to $2.427$, compared with $2.688$ when reusing the Short token set.

\begin{figure}[t]
    \centering
    \includegraphics[width=\columnwidth]{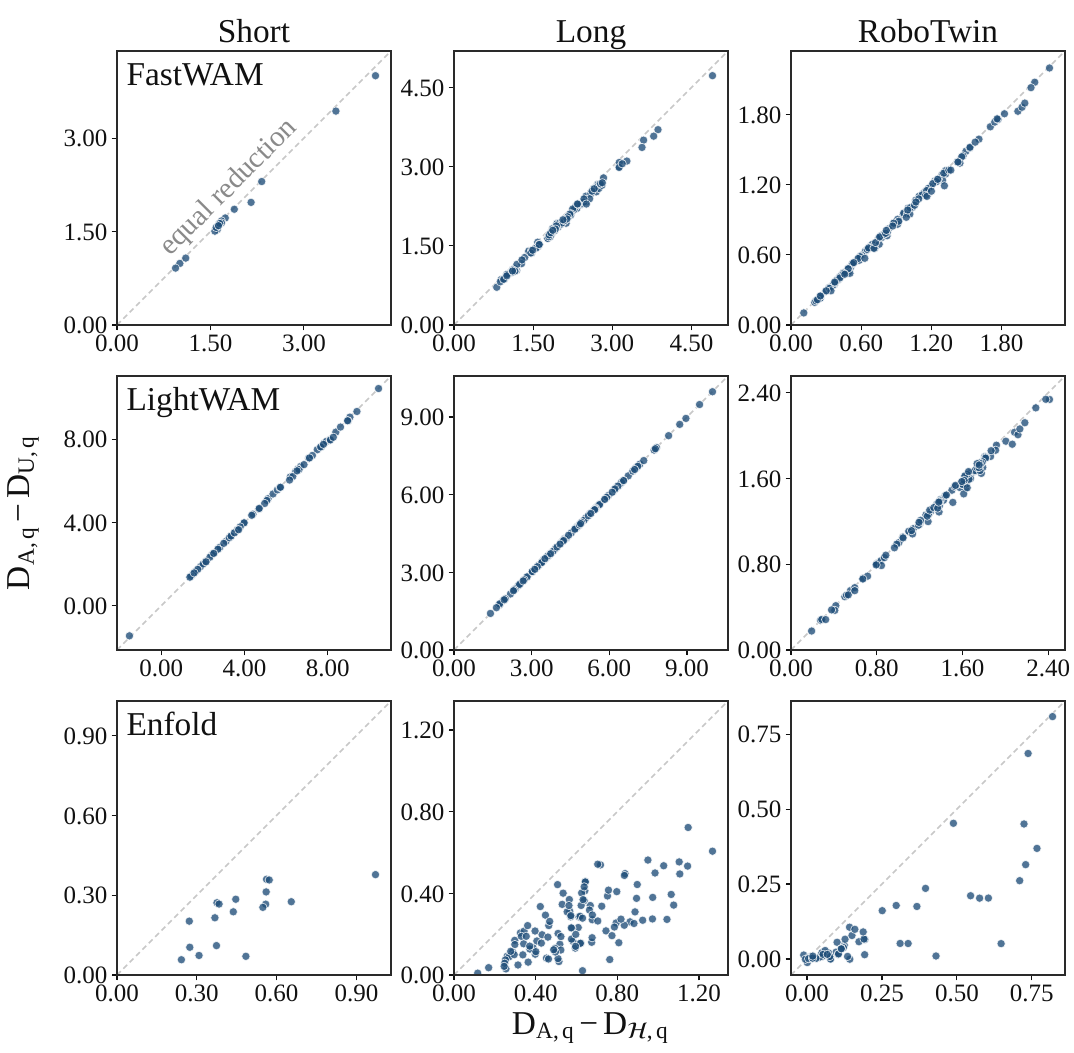}
    \caption{
    Action error reduction for individual evaluation queries under PGD.
    Each point compares the reduction from restoring states at $\mathcal H$ on the horizontal axis with the reduction from removing $p_q$ on the vertical axis.
    The dashed diagonal denotes equal reductions.
    Axis limits differ across panels.
    }
    \label{fig:query_reduction}
\end{figure}

Residual component removal retains most of the state restoration gain in FastWAM and LightWAM, but a smaller fraction in Enfold, as shown in Table~\ref{tab:gain_retention}.
Under PGD on Long, $R_{U\mid\mathcal H}$ is $94.9\%$, $99.96\%$, and $41.7\%$ for FastWAM, LightWAM, and Enfold, respectively.
This architectural difference persists across the evaluated attacks, although the retention in Enfold varies more across settings.
Residual component removal also yields lower mean action error than random removal in all reported comparisons.
The controls match projection rank but do not generally match projection magnitude.
Figure~\ref{fig:query_reduction} shows that the reductions from state restoration and residual component removal are close for most FastWAM and LightWAM queries, whereas Enfold exhibits larger differences.

\begin{figure}[t]
    \centering
    \includegraphics[width=0.88\columnwidth]{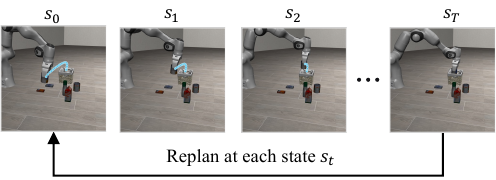}
    \caption{
    \textbf{Closed-loop replanning.}
    The policy replans at successive states reached during execution.
    Each $s_t$ denotes a replanning state rather than an individual simulator step.
    }
    \label{fig:closed_loop_replan}
\end{figure}

To assess whether these action effects translate into task success, we apply both interventions during closed-loop execution.
As illustrated in Fig.~\ref{fig:closed_loop_replan}, the policy predicts a new action chunk at each replanning state reached during execution.
At each replanning state, we compute adversarial and matched clean internal states from observations of the same current physical state, then restore the key states at $\mathcal H$ or remove $p_q$ before predicting an action chunk.
The policy executes 10 actions in LIBERO and 24 in RoboTwin before the next replanning point.
Clean reference states are recomputed at the states reached by each rollout because different conditions may follow different trajectories.
Table~\ref{tab:task_success} reports the number of successful rollouts under PGD for the same 30 initializations in each model and setting.

\begin{table*}[t]
\centering
\caption{
\textbf{Closed-loop task success under PGD.}
Entries report successful rollouts out of 30 prespecified initializations (higher is better).
All conditions use the same initializations within each model and setting, with PGD optimized using the main action MSE objective.
Gray rows highlight the two ResWAM interventions.
}
\label{tab:task_success}

\setlength{\tabcolsep}{3pt}
\renewcommand{\arraystretch}{1.18}

\resizebox{\textwidth}{!}{%
\begin{tabular}{@{}l@{\hspace{8pt}}*{9}{c}@{}}
\toprule
&
\multicolumn{3}{c}{\textbf{Short}} &
\multicolumn{3}{c}{\textbf{Long}} &
\multicolumn{3}{c}{\textbf{RoboTwin}} \\
\cmidrule(lr){2-4}
\cmidrule(lr){5-7}
\cmidrule(l){8-10}

\textbf{Execution condition}
& \textbf{FastWAM} & \textbf{LightWAM} & \textbf{Enfold}
& \textbf{FastWAM} & \textbf{LightWAM} & \textbf{Enfold}
& \textbf{FastWAM} & \textbf{LightWAM} & \textbf{Enfold} \\
\midrule

Clean
& 29/30 & 30/30 & 30/30
& 29/30 & 29/30 & 28/30
& 28/30 & 24/30 & 22/30 \\

Attack 
& 0/30 & 0/30 & 0/30
& 0/30 & 0/30 & 0/30
& 0/30 & 0/30 & 0/30 \\

Full State Restoration
& 29/30 & 30/30 & 30/30
& 28/30 & 29/30 & 28/30
& 28/30 & 22/30 & 16/30 \\

\textbf{ResWAM: Key State Restoration}
& \graynum{26/30} & \graynum{29/30} & \graynum{0/30}
& \graynum{19/30} & \graynum{1/30} & \graynum{0/30}
& \graynum{21/30} & \graynum{4/30} & \graynum{3/30} \\

\textbf{ResWAM: Residual Component Removal}
& \graynum{19/30} & \graynum{30/30} & \graynum{0/30}
& \graynum{7/30} & \graynum{1/30} & \graynum{0/30}
& \graynum{21/30} & \graynum{3/30} & \graynum{0/30} \\

\bottomrule
\end{tabular}%
}
\end{table*}

\begin{figure}[t]
    \centering
    \includegraphics[width=\columnwidth]{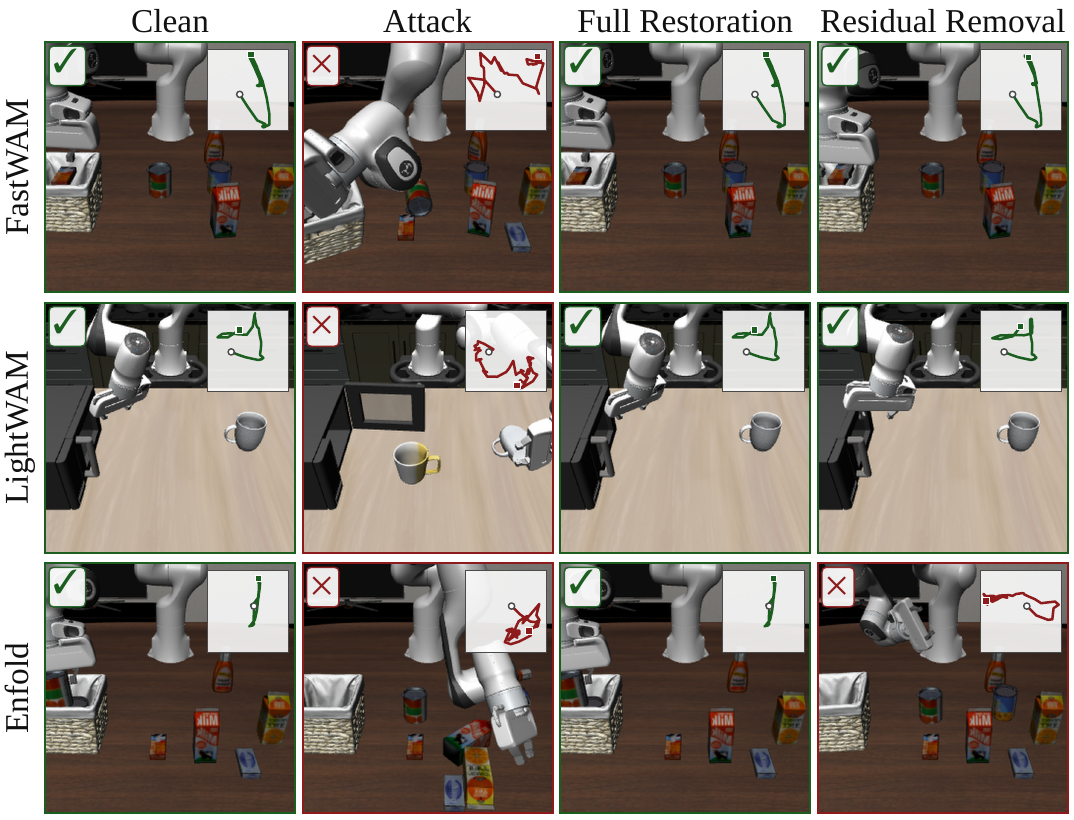}
    \caption{
    \textbf{Illustrative closed-loop executions on Long.}
    Rows correspond to FastWAM, LightWAM, and Enfold, and columns show Clean, Attack, Full Restoration, and Residual Removal.
    Within each row, conditions share the same task and initialization but may reach different physical states.
    Green and red borders indicate task success and failure, respectively.
    }
    \label{fig:closed_loop_examples}
\end{figure}

Table~\ref{tab:task_success} shows that the two ResWAM interventions recover closed-loop task success under PGD in several model and setting combinations, whereas attack alone yields zero successful rollouts.
On Short, key state restoration and residual component removal achieve $26/30$ and $19/30$ successful FastWAM rollouts, and $29/30$ and $30/30$ for LightWAM, respectively.
For LightWAM, residual component removal matches the clean success count of $30/30$.
On Long, the two interventions achieve $19/30$ and $7/30$ successful FastWAM rollouts, while both achieve $1/30$ for LightWAM.
For comparison, full state restoration at $\mathcal M$ achieves $28/30$, $29/30$, and $28/30$ successful Long rollouts for FastWAM, LightWAM, and Enfold, respectively.
On RoboTwin, both interventions achieve $21/30$ successful FastWAM rollouts, while key state restoration and residual component removal achieve $4/30$ and $3/30$ for LightWAM, respectively.
For Enfold, state restoration recovers $3/30$ successful rollouts on RoboTwin, whereas residual component removal does not recover task success in the evaluated settings.
Together with the action error and retention results in Tables~\ref{tab:main_action_error} and~\ref{tab:gain_retention}, these findings show that interventions on the identified internal states and projected residual components can affect both action predictions and closed-loop task outcomes.
Figure~\ref{fig:closed_loop_examples} illustrates closed-loop executions on Long, including successful task recovery through residual component removal
in FastWAM and LightWAM.
We next examine whether action error reductions persist at states reached during Long execution in Sec.~\ref{sec:visited_states}.

\begin{figure}[t]
    \centering
    \includegraphics[width=\columnwidth]{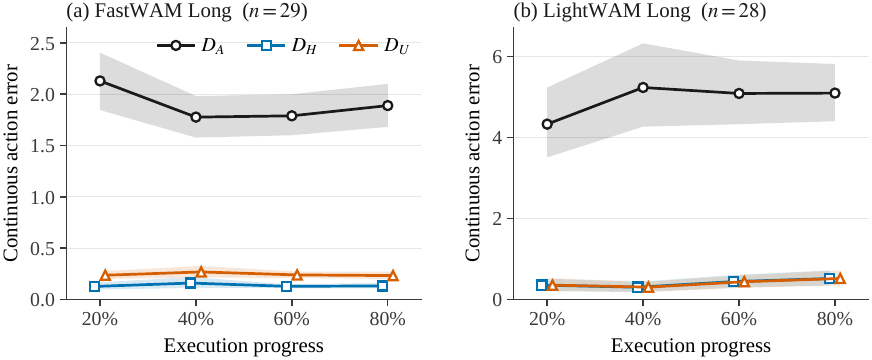}
    \caption{
    Mean action error at four sampled positions during Long execution.
    Shaded bands show 95\% bootstrap confidence intervals over episodes.
    At each physical state, adversarial and intervened actions are compared with the clean prediction recomputed from the corresponding unperturbed observation.
    }
    \label{fig:visited_states}
\end{figure}

\subsection{Action Error Reduction During Execution}
\label{sec:visited_states}
The Long results in Sec.~\ref{sec:main_results} show that substantial action error reductions do not always translate into task recovery.
We further examine whether these reductions persist at states reached during closed-loop execution.
For FastWAM and LightWAM, we sample internal states at $20\%$, $40\%$, $60\%$, and $80\%$ of Long rollouts.
At each sampled state, we compare adversarial and intervened actions with the clean action recomputed from the unperturbed observation of the same physical state.

As shown in Fig.~\ref{fig:visited_states}, restoring internal states at $\mathcal H$ and removing residual components $p_q$  both reduce mean action error at all four sampled positions in both models.
For FastWAM, mean errors satisfy $D_{\mathcal H}<D_U<D_A$ across all four sampled positions in 152 state.
In eight initializations where restoration at $\mathcal H$ succeeds but residual removal fails, the latter still retains a mean $R_{U\mid\mathcal H}$ of $0.941$ across 64 state probes.
For LightWAM, similar reductions are observed across states reached under Attack.
At the 112 states reached under residual removal, mean $D_A$, $D_{\mathcal H}$, and $D_U$ are $4.933$, $0.403$, and $0.403$, respectively.

Since LightWAM evaluates 32 predicted actions but executes only the first 10 before replanning, we also evaluate the first 10 predicted actions used for execution.
Residual removal retains nearly all the restoration effect from restoring key internal states over these 10 actions, consistent with the full-chunk evaluation.
These results show that substantial action error reductions persist during execution, despite limited long-horizon task recovery.

\begin{table}[t]
\centering
\caption{
\textbf{Action error under residual injection.}
All entries report action error from the matched clean action predictions.
Residual denotes the residual component $p_q=$, Shuffled and Random denote residual components from other queries and random direction controls, respectively.
Gray rows highlight the ResWAM intervention.
Larger values indicate greater action changes.
}
\label{tab:residual_injection}

\scriptsize
\setlength{\tabcolsep}{3pt}
\renewcommand{\arraystretch}{1.12}

\begin{tabular*}{\columnwidth}{
@{\extracolsep{\fill}}llccc@{}}
\toprule
\textbf{Model} & \textbf{Setting}
& \textbf{Residual}
& \textbf{Shuffled}
& \textbf{Random} \\
\midrule

\multirow{3}{*}{\textbf{FastWAM}}
& Short
& \graynum{1.773} & 0.664 & 0.171 \\
& Long
& \graynum{1.798} & 1.233 & 0.139 \\
& RoboTwin
& \graynum{0.788} & 0.164 & 0.029 \\
\midrule

\multirow{3}{*}{\textbf{LightWAM}}
& Short
& \graynum{4.975} & 3.929 & 0.038 \\
& Long
& \graynum{4.710} & 2.300 & 0.029 \\
& RoboTwin
& \graynum{1.340} & 0.711 & 0.010 \\
\midrule

\multirow{3}{*}{\textbf{Enfold}}
& Short
& \graynum{0.439} & 0.395 & 0.083 \\
& Long
& \graynum{0.227} & 0.211 & 0.047 \\
& RoboTwin
& \graynum{0.0186} & 0.0142 & 0.0046 \\

\bottomrule
\end{tabular*}
\end{table}

\subsection{Residual Injection into Clean States}
\label{sec:residual_injection}

We further examine whether the residual components $p_q$  that reduce action error when removed from adversarial states can also increase action error when added to clean states.
For each query $q$, we add the residual component $p_q$ to the matched clean states at $\mathcal H$:
\begin{equation}
\widetilde Z_{q,\mathcal H}^{c,+U}
=Z_{q,\mathcal H}^{c}+p_q.
\label{eq:residual_injection}
\end{equation}
We continue the clean forward pass with the modified states, keeping the clean input and inference conditions unchanged.
Let $A_q^{+U}$ denote the resulting action prediction and $D_{+U,q}=d_q(A_q^{+U},A_q^c)$ its action error.
We compare its effect with those of shuffled residuals from other queries and random direction controls, denoted Shuffled and Random, respectively.

Table~\ref{tab:residual_injection} reports the mean action errors under PGD with the main attack objective.
Across all three models and settings, Residual injection produces larger mean action errors than Shuffled and Random injection.
For FastWAM, the mean action errors from Residual and Shuffled are $1.773$ and $0.664$ on Short and $1.798$ and $1.233$ on Long, respectively.
For LightWAM, Residual also exceeds Shuffled across all three settings.
These results provide further evidence that the projected residual components have measurable effects on action predictions.
Shuffled injection also produces nonzero action errors, showing that residuals from other queries can affect clean action predictions.

For Enfold, the differences between Residual and Shuffled injection require closer examination.
On Short, the 95\% bootstrap confidence interval for the difference between Residual and Shuffled is $[-0.027,0.115]$, which includes zero.
On Long, the task bootstrap interval is $[0.013,0.020]$, indicating a small positive difference.
Residual injection also yields larger mean action errors than random controls matched in projection norm on Short and Long, with 95\% confidence intervals of $[0.260,0.462]$ and $[0.138,0.230]$ for the differences, respectively.
Together, these results provide complementary intervention evidence that the identified residual components affect action predictions, while their dependence on residual source varies across models and settings.

\section{Conclusion}
\label{sec:conclusion}

Our findings support evaluating internal interventions through both continuous action error and closed-loop task success.
In the long-horizon setting, substantial reductions in continuous action error at sampled states reached during execution can coexist with limited task recovery.
The present analysis relies on matched clean internal states and is limited to simulation.
Future work should investigate how to estimate or suppress the identified residual components without matched clean references at inference.
The resulting defenses should be assessed by task success in closed-loop experiments on physical robots under visual adversarial attacks.
The resulting defenses should be assessed by task success in closed-loop experiments on physical robots under visual adversarial attacks.

{
    \small
    \bibliographystyle{ieeenat_fullname}
    \bibliography{main}
}


\end{document}